\documentclass{article}

\usepackage[T1]{fontenc}
\usepackage{iclr2027_conference,times}
\usepackage{amsmath,amssymb,mathtools}
\usepackage{booktabs,array,multirow}
\usepackage{placeins}
\usepackage{needspace}
\usepackage{float}
\usepackage{graphicx}
\usepackage{xcolor}
\usepackage{enumitem}
\usepackage{microtype}
\usepackage[
    colorlinks=true,
    citecolor=blue,
    linkcolor=blue,
    urlcolor=black,
    hypertexnames=false
]{hyperref}
\usepackage{url}
\usepackage{xurl}
\usepackage{algorithm}
\usepackage{algpseudocode}

\newcommand{\Dice}{\operatorname{Dice}}

\title{Rare but Sufficient: Extremely Sparse Native Supports in Frozen Vision Representations}
\author{Anghong Du, Junkai Liu, Le Zhang\\University of Birmingham}

\iclrfinalcopy

\hypersetup{pdftitle={Rare but Sufficient: Extremely Sparse Native Supports in Frozen Vision Representations},pdfauthor={Anghong Du, Junkai Liu, Le Zhang}}
\begin{document}
\maketitle
\lhead{Preprint}

\begin{abstract}
Frozen vision foundation models provide dense representations for downstream segmentation, yet these representations are typically used in full. Random-subset analyses reveal substantial diffuse redundancy. Their average-case results, however, leave open whether rare native supports can sustain unusually strong segmentation performance at extreme sparsity. To study this question without changing the representation basis, we define a support as a fixed dataset-level subset of the original spatial feature maps. We physically remove all other channels, discard the discovery model, and train a fresh decoder from scratch. Because exhaustive enumeration is infeasible, we use a coarse-to-fine backward search with fresh-decoder acceptance to identify candidate supports. On ACDC with frozen DINOv3 features, four of 384 native channels achieve a development Dice of 0.787, compared with 0.807 for the full representation. None of 512 uniformly sampled four-channel supports reaches this score. On unseen patients, the fixed support retains 95.2\% of full-decoder Dice. Across ten additional discovery runs, independently selected supports contain only five to eight channels, each retaining at least 95\% of its corresponding full-decoder test Dice. After excluding the four coordinates of the primary ACDC support from the search space, a separate search recovers a 13-channel support with comparable performance, demonstrating that high-performing native supports are not unique. The same qualitative sparse-support phenomenon recurs on COCO, ADE20K, M\&Ms, MSD Liver, and G1020, spanning distinct anatomical targets, imaging settings, and visual domains, although the degree of sparsity varies across tasks. With a freshly trained decoder, the ACDC support also transfers directly to M\&Ms, showing that sparse native-support structure can persist across related datasets. Together, these results indicate that redundancy in frozen dense representations is highly structured: broadly distributed task information can coexist with rare, non-unique, highly capable native supports. Code will be released on GitHub after the review process.
\end{abstract}

\section{Introduction}

Frozen vision encoders provide spatial features for correspondence, object discovery and segmentation \citep{caron2021emerging,amir2022deep,oquab2024dinov2,simeoni2025dinov3}. Random-subset analyses offer a view of how task-relevant information is distributed within pretrained representations: uniformly sampled coordinate subsets recover much of the full-representation performance beyond a task- and pretraining-dependent width \citep{nanda2023diffused}. This pattern reveals substantial diffuse redundancy, with predictive information accessible from many different subsets of the representation.
Diffuse redundancy, however, does not fully characterize the predictive capability of small coordinate subsets. The performance of a typical subset at a given width need not reflect that of a particular combination at the same width. Poor average performance at extreme sparsity can therefore coexist with rare, highly predictive subsets. Findings of sparse predictive coordinates in language models and frozen medical-image encoders further motivate examining these combinations in spatial representations \citep{durrani2023salient,nooralahzadeh2026sparse}.

\begin{figure}[t]
\centering
\includegraphics[width=\linewidth]{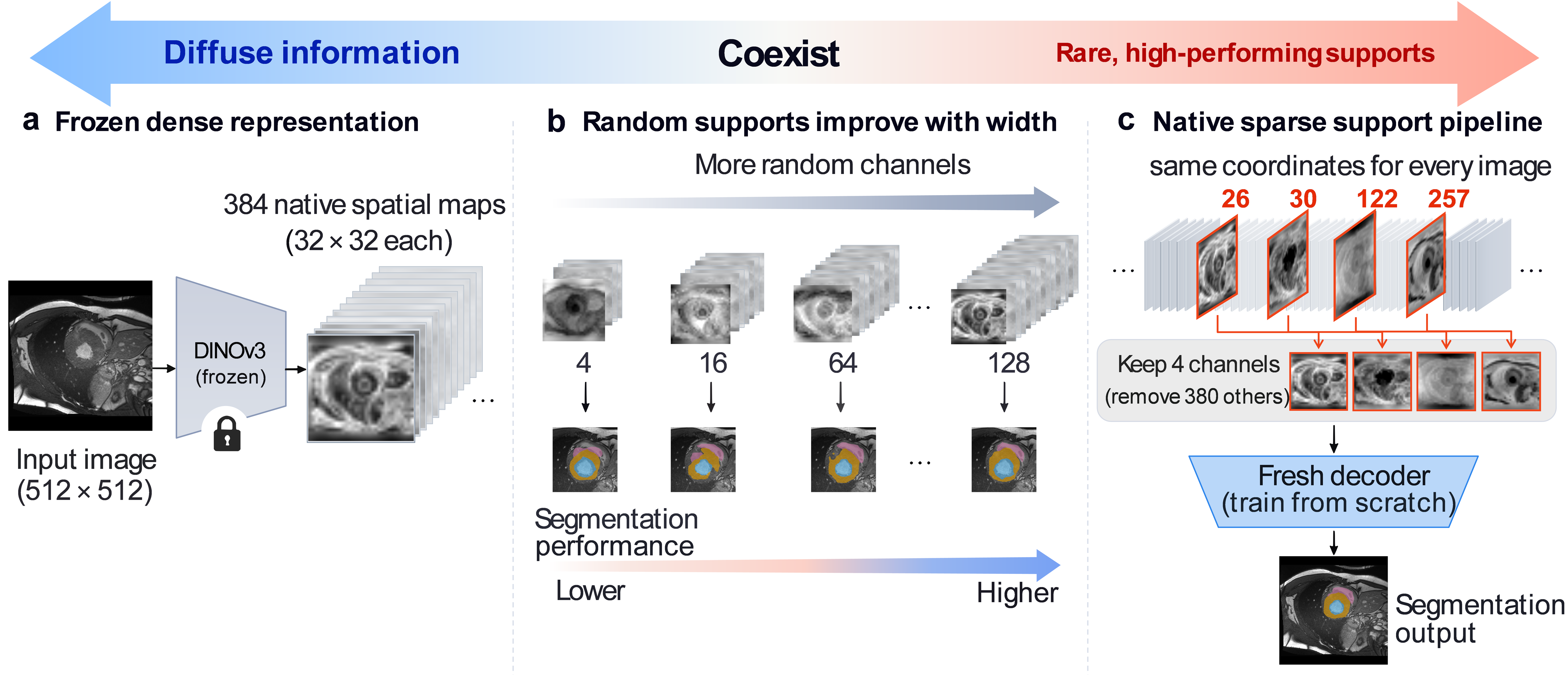}
\caption{\textbf{Diffuse information and rare sparse supports are compatible.}
\textbf{a}, A frozen encoder produces a dense collection of native spatial feature maps.
\textbf{b}, Random-support performance typically improves as more native maps are retained.
\textbf{c}, A native support fixes the same channel coordinates for every image; all other maps are removed and a fresh decoder is trained from scratch using only the retained maps. Our experiments test whether rare sparse supports can remain highly predictive despite the broad random-support trend.}
\label{fig:overview}
\end{figure}

In this paper, we study native supports to characterize predictive structure beyond random-subset averages. A native support is a fixed dataset-level subset of the encoder's original spatial feature maps. Every image retains the same channel coordinates, and the representation basis remains unchanged. For each support, we remove all other maps, discard the discovery model, and train a fresh decoder from scratch using only the retained maps (Figure~\ref{fig:overview}). The matched decoder using all channels, denoted Full, provides the performance reference, while uniformly sampled same-width supports characterize how unusual the selected support is.

Our experiments show that broadly distributed task information coexists with rare, highly predictive native supports at extreme sparsity. On ACDC with frozen DINOv3 features, a four-channel support (4/384 native maps) reaches 0.772 test Dice versus 0.811 for the matched Full decoder, retaining 95.2\%. In the development analysis used for discovery, the same support reaches 0.787 Dice versus 0.807 for Full, and none of 512 uniformly sampled four-channel supports reaches its score.

We identify candidate supports using Patience-Annealed Backward Feature Elimination (PA-BFE), a coarse-to-fine search that ranks retained maps by current-decoder knockout-loss increments and accepts deletions using fresh-decoder development performance. Ten additional searches recover 5--8-channel supports, each retaining at least 95\% of its same-seed Full test Dice. High-performing supports are also non-unique: a separate search excluding the original four coordinates yields a disjoint 13-channel support with 0.773 test Dice versus 0.811 for Full, retaining 95.3\%. Complete single-deletion audits reject every immediate child of both supports under the development acceptance criterion.
Across M\&Ms, MSD Liver, G1020, COCO and ADE20K, fixed sparse supports also retain most of their matched Full decoders' test Dice. Comparisons across datasets, frozen encoders and decoder architectures show that the support widths found depend strongly on the setting. The fixed ACDC coordinates also transfer directly to M\&Ms with a freshly trained target decoder. Together, these results distinguish the performance of typical coordinate subsets from the predictive capability of rare native combinations, providing a more detailed account of how task-relevant information is organized in frozen visual representations.
\section{Related Work}

\subsection{Redundancy and sparse predictive structure}

Our work builds on analyses of redundancy in pretrained representations. Representation-similarity studies provide a geometric perspective on redundancy, with \citet{nguyen2021wide} examining how network width and depth affect hidden representations across architectures. At the coordinate level, \citet{nanda2023diffused} evaluate randomly sampled subsets of different widths using independently trained probes and representation-similarity measures. They find that the width needed to recover most of the full representation's predictive performance depends on the task and pretraining.

Coordinate subsets can also be selected for task relevance. Linguistic correlation analysis identifies predictive neurons in language models \citep{durrani2023salient}. In frozen CT encoders, finding-specific coordinate scores and sparse mean-difference probes support radiological classification \citep{nooralahzadeh2026sparse}. We study this coordinate-level structure in segmentation, where each retained coordinate is a complete spatial feature map. We compare fixed selected supports with same-width random supports to distinguish typical subset performance from the predictive capability of particular combinations of native maps.

\subsection{Dense visual representations and channel selection}

Frozen patch features provide the spatial information needed to extend coordinate-level analysis to segmentation \citep{caron2021emerging,amir2022deep,oquab2024dinov2,simeoni2025dinov3}. Register tokens and feature upsampling address the spatial organization and resolution of these features \citep{darcet2024registers,fu2024featup}. Segmentation methods exploit feature affinities, distill correspondences, or learn from masks derived from self-supervised features \citep{wang2022self,melaskyriazi2022deep,hamilton2022stego,wang2023cutler}. In-context methods use annotated examples to guide prediction \citep{cuttano2026insid3}.

Feature maps can also be adapted or combined for a task through learned adapters and projections, feature queries, and sparse feature fusion \citep{li2025dinounet,bi2025dfq,wu2024e2enet}. OIParts explicitly selects DINOv2 and diffusion channels for each part using within-part variation in an annotated reference \citep{dai2024oiparts}. Its selected channels define the feature similarities used to transfer part labels. In our setting, the same native channel indices are retained for every image, and the selected maps form the entire input to a freshly trained segmentation decoder. This evaluates their joint predictive capability.

\subsection{Feature selection, model sparsity, basis changes and multiple supports}

Feature selection provides a methodological starting point for native-support discovery. Stochastic Gates and LassoNet select input variables while learning a nonlinear predictor \citep{yamada2020stg,lemhadri2021lassonet}. These methods impose sparsity on the predictor's inputs. Weight pruning and sparse-network training act on model parameters and connectivity \citep{sanh2020movement,lee2021lamp,evci2020rigl}, while structural pruning removes filters or coupled parameter groups \citep{chen2021oto,sui2021chip,fang2023depgraph}. We use input selection to study the frozen representation: we discover subsets of its output maps and evaluate their predictive capability with fresh decoders.

The interpretation of input sparsity also depends on how those inputs are defined. A small set of concepts or learned factors can provide a compact representation without being a subset of the original channels. Concept bottleneck approaches use intermediate concept representations for prediction \citep{koh2020concept,yuksekgonul2023pcbm}, and CRAFT obtains concept directions by factorizing activations \citep{fel2023craft}. Matryoshka Representation Learning trains a representation whose nested coordinate prefixes support prediction at different widths \citep{kusupati2022matryoshka}. These approaches construct or train the representation used for analysis or prediction. We examine sparsity within an existing native basis, keeping that basis fixed throughout selection and evaluation.

Once the basis is fixed, a further question is whether a predictive support is unique. Multiple predictive sets have been studied in Markov-boundary discovery and Bayesian families of near-optimal subsets \citep{statnikov2013multiple,kowal2022bayesian}. We examine this multiplicity in segmentation by excluding all coordinates of the primary support and searching for a disjoint alternative with comparable predictive performance. Separately, complete single-deletion audits assess the local irreducibility of the resulting supports under the development acceptance criterion.

\section{Probing Native Support Structure}
\label{sec:method}

\subsection{Native Supports and Fresh-Decoder Evaluation}

For an image $x$, a frozen encoder $f$ produces a spatial representation
$X(x)=f(x)\in\mathbb{R}^{D\times H\times W}$.
Each native channel is a complete $H\times W$ spatial feature map.
A dataset-level support $S\subseteq[D]$, where $[D]=\{0,\ldots,D-1\}$,
selects the same channel coordinates for every image.
The corresponding representation is $X_S(x)=X(x)[S,:,:]$.
Let $\mu\in\mathbb{R}^{D}$ be the channelwise mean computed from the
training features.
The mean-centered support input is
$\widetilde X_S(x)=X_S(x)-\mu_S$,
where $\mu_S$ is broadcast over spatial locations.

Support extraction gathers the retained maps from the frozen
representation, without projection or channel mixing.
Channels outside $S$ are removed, leaving an input tensor of width $|S|$.
We discard any discovery model and train a fresh decoder
$g_S$ from scratch on $\widetilde X_S$ under a fixed evaluation
protocol $\mathcal{C}$.
Within each comparison, $\mathcal{C}$ fixes the training, development
and test splits, decoder architecture, optimization, training budget,
checkpoint-selection rule, evaluation metric, and decoder seed.

For an evaluation split $E$, let $M_{\mathcal{C}}^{E}(S)$ denote the
Dice of $g_S$ on that split.
The matched Full decoder uses all $D$ native channels under the same
protocol.
We report the retained channel fraction $|S|/D$ and the Full-relative
Dice retention:
\begin{equation}
R_{\mathcal{C}}^{E}(S)
=
\frac{M_{\mathcal{C}}^{E}(S)}
     {M_{\mathcal{C}}^{E}([D])}.
\label{eq:retention}
\end{equation}
We use $E=\mathrm{dev}$ during discovery and $E=\mathrm{test}$ for
final evaluation.
Throughout the paper, \emph{sufficient} describes supports that preserve
most of the matched Full decoder's Dice.

\subsection{Discovering Candidate Supports}

We search for a compact support by first obtaining a suitable starting
set and then progressively deleting channels.
Candidate confirmation and deletion decisions use the same
development-performance criterion. For a tolerance
$\epsilon_{\mathrm{search}}>0$, the acceptance floor is:
\begin{equation}
\tau_{\mathcal C}
=
M_{\mathcal C}^{\mathrm{dev}}([D])
-
\epsilon_{\mathrm{search}}.
\label{eq:acceptance}
\end{equation}
A nonempty support $S$ passes when
$M_{\mathcal C}^{\mathrm{dev}}(S)\geq\tau_{\mathcal C}$.
The floor is fixed throughout a search.

\textbf{Obtaining a starting support.}
We develop Dense-STG, a map-level adaptation of Stochastic Gates
(STG)~\citep{yamada2020stg}, to propose compact supports from frozen
dense representations.
For each native channel $j\in[D]$, a learnable parameter
$\alpha_j\in\mathbb R$ controls one stochastic scalar gate.
The gate is shared across spatial locations and examples, so it acts
on a complete feature map rather than individual spatial activations.
With the encoder frozen, we jointly optimize the gate parameters and
a segmentation decoder on the training data, adding a sparsity penalty
summed over channels.

After training, we form deterministic gate values
$\bar z_j=\operatorname{clip}(\alpha_j,0,1)$ and retain the channels
whose values are at least $0.5$:
$
S_{\mathrm{gate}}=\{j\in[D]:\bar z_j\geq0.5\}.
$
This yields a candidate support.
We discard the gates and jointly trained decoder, physically gather
the selected maps, and evaluate the candidate under the fresh-decoder
protocol defined above.
A nonempty candidate that meets the criterion can serve as the
starting support $S_{\mathrm{init}}$.
Searches initialized directly from Full instead use
$S_{\mathrm{init}}=[D]$.

\textbf{Ranking deletion proposals.}
We reduce $S_{\mathrm{init}}$ using Patience-Annealed Backward Feature
Elimination (PA-BFE), which first tries coarse deletions and then
performs local search.
To choose which maps to try removing, PA-BFE measures how the current
decoder's development loss changes when each map is separately set
to zero.
For a current support $S$ and native index $i\in S$, let
$\widetilde X_S^{(i\leftarrow0)}$ denote the mean-centered input with
map $i$ zeroed at every spatial location.
Let $\mathcal L_{\mathrm{dev}}(\widetilde X;g)$ be the segmentation
loss of decoder $g$ on the development set with input $\widetilde X$.
With $g_S$ fixed in evaluation mode and the input width unchanged,
we compute:
\begin{equation}
d_i(S)
=
\mathcal L_{\mathrm{dev}}\!\left(
\widetilde X_S^{(i\leftarrow0)};g_S
\right)
-
\mathcal L_{\mathrm{dev}}\!\left(
\widetilde X_S;g_S
\right).
\label{eq:knockout}
\end{equation}
Channels with smaller $d_i(S)$ are tried first, with ties broken by
native index.
This score determines the trial order, not whether a deletion is accepted.

\textbf{Evaluating proposed deletions.}
A proposed deletion removes a nonempty proper subset $A$ of $S$,
leaving $S'=S\setminus A$.
We accept the deletion when the reduced support's fresh-decoder score
satisfies $M_{\mathcal C}^{\mathrm{dev}}(S')\geq\tau_{\mathcal C}$.
Acceptance updates the support to $S'$ and triggers a new ranking
using its decoder $g_{S'}$; rejection leaves the support and decoder
unchanged.
For both starting-support confirmation and deletion trials, a
previously completed fresh-decoder evaluation may be reused when its
full evaluation configuration matches.
Otherwise, we train a new decoder from scratch on the physically
gathered, mean-centered input.

\textbf{Coarse and local search.}
PA-BFE first tests multi-channel deletions using prefixes of the current
ranking, in descending block sizes. Rejection advances to the next
smaller block on the same parent, whereas acceptance restarts the
coarse schedule on the updated support. Once all scheduled proposals
are rejected, the search switches permanently to the local stage.

Local search begins with single-channel trials in ranking order,
skipping deletions already rejected for the current parent.
Each accepted deletion clears this failure record for the updated
support. When consecutive accepted steps reach the current patience
threshold, the controller tries a wider deletion using a ranking prefix.
The search stops when only one channel remains or when every
single-channel deletion from the current support has been rejected;
the latter certifies single-deletion local irreducibility under
$\mathcal C$ with respect to the development acceptance floor.
Supplement~\ref{app:implementation} details the gate parameterization
and evaluation reuse conditions. Supplement~\ref{app:pabfe-controller}
gives the exact coarse schedule, and Algorithm~\ref{alg:local-exact}
specifies the local-stage patience and backoff rules.

\FloatBarrier
\section{Experiments}
\label{sec:experiments}

\subsection{Experimental setup}
ACDC cardiac MRI is the primary setting for our support-space analysis,
repeated discovery and decoder-seed comparisons~\citep{bernard2018acdc}.
Additional experiments examine setting dependence using M\&Ms cardiac MRI, G1020 retinal segmentation, MSD Liver CT, ADE20K scene parsing with 150 semantic categories and COCO with 80 object categories~\citep{campello2021mnms,bajwa2020g1020,antonelli2022msd,zhou2017ade20k,lin2014coco}.
We use frozen DINOv3 ViT-S/16, DINOv2 ViT-S/14, and SAM3 features
\citep{simeoni2025dinov3,oquab2024dinov2,carion2026sam3},
with a compact U-Net as the default decoder~\citep{ronneberger2015unet}.
Primary experiments use $32\times32$ labels.
The finer-label ACDC comparison uses $128\times128$ supervision and
evaluation while retaining the $32\times32$ native feature grid.
Support-evaluation decoders are trained for 20,000 steps, with checkpoints
selected by development Dice.
Development sets are used for support discovery and checkpoint selection, while held-out test sets are reserved for final evaluation. Exact split sizes and construction details are provided in Supplementary Table~\ref{tab:dataset-splits} and Supplement~\ref{app:implementation}.

\subsection{Rare but Sufficient at Extreme Sparsity}
\label{sec:primary}

Extreme sparsity does not necessarily imply a corresponding loss of
predictive performance. On ACDC with frozen DINOv3, the support
$S^{(1)}=\{26,30,122,257\}$ retains only 4 of 384 native maps (1.04\%), yet reaches 0.787 development Dice compared with 0.807 for Full, retaining 97.5\% of Full's score.
The striking aspect of this result is its position within the
random-support landscape. As shown in
Figure~\ref{fig:acdc-landscape}(a), 512 uniformly sampled four-channel
supports achieve only $0.644\pm0.030$ development Dice
(population standard deviation), and none reaches $S^{(1)}$.
Indeed, the four-channel support performs comparably to the mean of
random supports containing 48--64 channels. Thus, at extreme
sparsity, support composition can produce an order-of-magnitude
difference in the number of channels needed to reach similar
predictive performance.

The same separation persists on the held-out test set. $S^{(1)}$ reaches 0.772 test Dice versus 0.811 for Full, retaining 95.2\%, whereas 128 same-width random supports average 0.628 test Dice (Supplementary Table~\ref{tab:acdc-random}). Consistent with the development comparison, the observed 0/512 count places a one-sided 95\% binomial-reference upper bound of 0.583\% on the probability that a uniformly sampled four-channel support reaches the development score of $S^{(1)}$ (Supplement~\ref{app:implementation}).

From the same 17-channel starting set, greedy and random-order deletion also recover compact supports with test Dice close to that of $S^{(1)}$ (Supplementary Table~\ref{tab:search-comparison}, panel~A). Together, these results identify a highly atypical region of the native support space in which most of Full's predictive performance is concentrated into only a few original feature maps.

\subsection{Repeated Discovery and Tolerance Dependence}
\label{sec:repeated-discovery}

\begin{figure}[t]
\centering
\includegraphics[width=\linewidth]{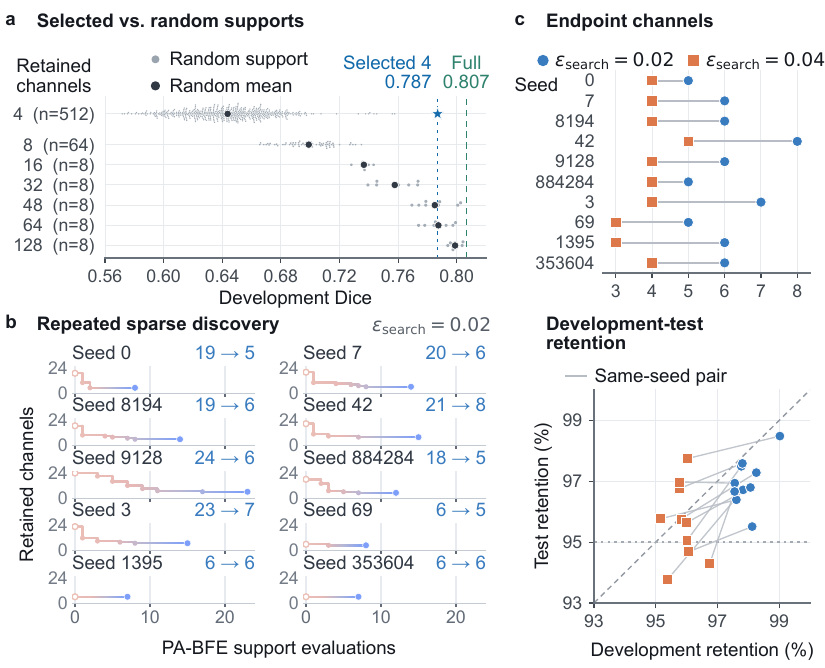}
\caption{\textbf{Sparse-support performance, discovery, and tolerance dependence on ACDC.}
\textbf{(a)}, Development Dice for random supports of different sizes,
compared with the selected four-channel support and Full.
\textbf{(b)}, Ten additional PA-BFE search trajectories at
$\epsilon_{\mathrm{search}}=0.02$; steps indicate accepted deletions.
\textbf{(c)}, Paired endpoint sizes (top) and development--test retention
relative to same-seed Full (bottom) at
$\epsilon_{\mathrm{search}}=0.02$ and $0.04$.
Gray lines connect same-seed pairs; dashed lines indicate equal
retention and 95\% test retention.}
\label{fig:acdc-landscape}
\label{fig:discovery-pairs}
\end{figure}

High predictive retention at extreme sparsity is reproducible across
independent searches. As shown in Figure~\ref{fig:acdc-landscape}(b),
ten additional ACDC searches at
$\epsilon_{\mathrm{search}}=0.02$ begin from supports ranging from
6 to 24 channels, yet converge to a much narrower range of
5--8-channel endpoints. As shown in Figure~\ref{fig:acdc-landscape}(c), all ten endpoints retain at least 95\% of their same-seed Full test Dice.
The recovered supports also exhibit substantial coordinate recurrence across runs. Channels 122 and 257 appear in all ten endpoints, while channels 26 and 30 appear in nine and eight, respectively. On two additional patient-level train/development splits, the four and eight channel endpoints shared three and four coordinates with the original $S^{(1)}$ and retained 97.20\% and 99.63\% of their matched Full test Dice, respectively (Supplementary Table~\ref{tab:support-stability}, panel~B). Thus, repeated discovery does not simply reproduce the same support,
but repeatedly identifies a compact family of high-retention supports with a strongly recurring core of native channels.

Figure~\ref{fig:acdc-landscape}(c) shows the tolerance trade-off.
Increasing $\epsilon_{\mathrm{search}}$ from 0.02 to 0.04 shifts the
paired endpoints from 5--8 to 3--5 channels, while seven of ten
looser-tolerance endpoints retain at least 95\% of their same-seed
Full test Dice. Thus, relaxing the development acceptance criterion yields smaller supports, but with less consistent retention on the test set. Supplement~\ref{app:tolerance} and Supplementary
Table~\ref{tab:tolerance-paired} provide the search details and
individual endpoints.

\subsection{Composition and Non-Uniqueness of Sparse Supports}
\label{sec:composition}
\label{sec:disjoint}

\begin{figure}[!t]
\centering
\includegraphics[width=\linewidth]{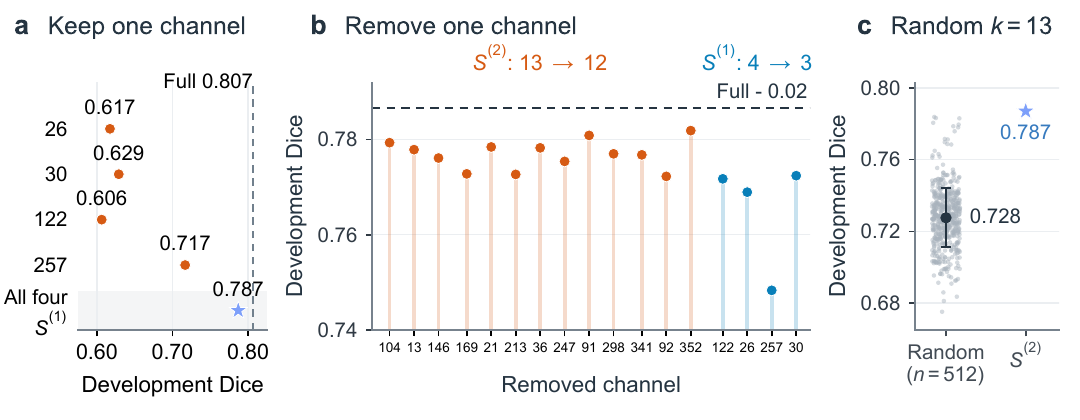}
\caption{\textbf{Composition and non-uniqueness of sparse supports.}
The supports satisfy $S^{(1)}\cap S^{(2)}=\varnothing$ by construction.
\textbf{(a)}, Individual constituents versus the complete four-channel
$S^{(1)}$ in development Dice; the dashed line marks Full.
\textbf{(b)}, Single-channel deletions from $S^{(1)}$ (blue) and
$S^{(2)}$ (orange). All children fall below the acceptance floor,
Full $-\,0.02$.
\textbf{(c)}, $S^{(2)}$ versus 512 uniformly sampled 13-channel supports
from the full native basis in development Dice.
The marker and bar show the random-support mean and population
standard deviation; none reaches $S^{(2)}$.}
\label{fig:disjoint}
\end{figure}

\textbf{Composition.}
The performance of $S^{(1)}$ does not arise from a single dominant
channel. As shown in Figure~\ref{fig:disjoint}(a), the strongest
constituent, channel 257, achieves 0.717 development Dice, retaining
88.8\% of Full's score, compared with 0.787 and 97.5\% for
$S^{(1)}$. Simple activation statistics also fail to recover the same
performance: RMS Top-4 and variance Top-4 achieve 0.650 and 0.709
development Dice, respectively (test comparisons and paired intervals in
Supplement~\ref{app:mechanism}).
The selected maps further carry image-dependent information that cannot
be explained by a fixed spatial pattern. Replacing the four maps with their pixelwise training-set means reduces test Dice from 0.765--0.772 to 0.261--0.264 across decoder seeds 17, 23, and 41 (control details and the paired interval for seed 17 in Supplement~\ref{app:mean-field}).
Together, these controls show that the predictive capability of
$S^{(1)}$ arises from the joint, image-dependent information carried by
the selected maps, rather than from a single dominant channel, a simple
activation ranking, or a fixed spatial template.

\textbf{Non-Uniqueness.}
The repeated searches above show substantial coordinate recurrence, raising the question of whether the coordinates of $S^{(1)}$ are required for high sparse-support performance.
To verify this, we excluded all four coordinates of $S^{(1)}$ from the
search space and ran a separate search.
This yielded
$S^{(2)}=\{13,21,36,91,92,104,146,169,213,247,298,341,352\}.$
Using 13 of 384 maps (3.39\%), $S^{(2)}$ matches the 0.787
development Dice of $S^{(1)}$ and reaches 0.773 test Dice versus
0.811 for Full, retaining 95.3\% (results across decoder seeds
and test confidence intervals in Supplementary Table~\ref{tab:fixed-support-seeds} and Supplement~\ref{app:second-followup}).

The strong performance of $S^{(2)}$ is not explained simply by its larger width. As shown in Figure~\ref{fig:disjoint}(c), 512 uniformly sampled 13-channel supports achieve a mean development Dice of $0.728\pm0.016$ (population standard deviation), and none reaches the 0.787 score of $S^{(2)}$ (additional random-support test comparisons in Supplement~\ref{app:second-followup}). Thus, an entirely disjoint coordinate set can recover essentially the
same predictive performance as $S^{(1)}$ while remaining highly atypical among same-width random supports. Despite sharing no channels, both supports distinguish cardiac structures within the heart more accurately than width-matched random supports, as measured by mean channel-wise AUROC (Supplementary Table~\ref{tab:acdc_anatomy_alignment}).

Finally, both solutions are locally irreducible under single-channel deletion. As shown in Figure~\ref{fig:disjoint}(b), complete deletion scans reject all four immediate children of $S^{(1)}$ and all thirteen of $S^{(2)}$ under Eq.~\eqref{eq:acceptance}. When deletion acceptance is based on mean development Dice across seeds 17, 23, and 41, the search reaches a different four-channel support, $\{30,78,122,257\}$. All four three-channel subsets of the original $S^{(1)}$ fall below the same-seed acceptance threshold at each of the three seeds (Supplementary Table~\ref{tab:support-stability}, panel~A). Thus, coordinate recurrence across searches does not imply a unique sparse solution: the frozen representation admits distinct disjoint high-performing supports, each locally irreducible under the original development acceptance criterion.

\FloatBarrier
\subsection{Sparse Support Performance and Setting Dependence}
\label{sec:settings}
\label{sec:generalization}
\label{sec:decoder-test}
\label{sec:label128}
\label{sec:cross-dataset}

\textbf{Cross-setting test performance.}
Across M\&Ms, MSD Liver, G1020, ADE20K and COCO, supports discovered with DINOv3 + U-Net retain 95.8--98.3\% of their matched Full test Dice (Table~\ref{tab:acdc-summary}), despite spanning cardiac MRI, liver CT,
retinal imaging, and natural images. On both M\&Ms and MSD Liver, excluding every channel in the original support yielded a disjoint alternative that retained over 95\% of
matched Full test Dice. Independent searches across three seeds also found high-retention supports on both datasets, although their widths varied (Supplementary Table~\ref{tab:disjoint-repeated}). On ACDC, the same four-channel $S^{(1)}$ also retains 94.5\% of Full test Dice when supervision and evaluation are increased from $32\times32$ to $128\times128$, while the native feature grid remains
$32\times32$ (random controls and CIs in Supplement~\ref{app:label128}). When Dice is computed on complete volumes at the original mask resolution and only structures present in the ground truth are scored, the four-channel supports retain 98.26\% of matched Full volumetric Dice on ACDC and 99.11\% on M\&Ms
(Supplementary Table~\ref{tab:volumetric-dice}).

\begin{figure}[!hb]
\centering
\includegraphics[width=\linewidth]{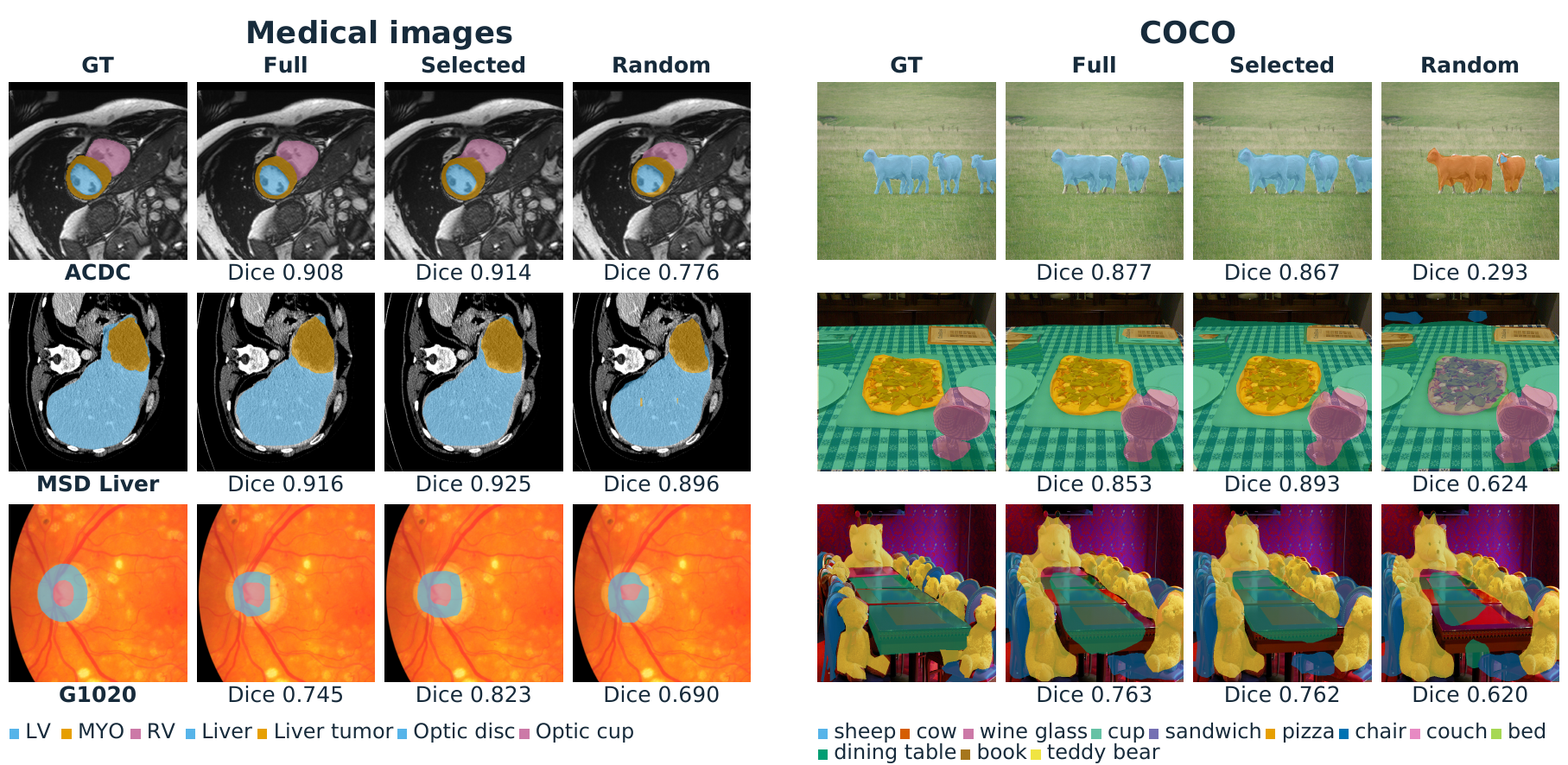}
\caption{\textbf{Test-set segmentation examples from ACDC, MSD Liver, G1020, and COCO.}
The left rows show ACDC, MSD Liver, and G1020; the right rows show COCO examples. Columns show ground truth, Full, selected, and a fixed same-width random support. Numbers report per-image Dice on the full original-image masks, averaged over all foreground classes for medical images and over foreground classes present in the ground truth for COCO.}
\label{fig:segmentation}
\end{figure}

\textbf{Qualitative analysis.}
Figure~\ref{fig:segmentation} shows how the quantitative retention in
Table~\ref{tab:acdc-summary} translates to the predicted masks.
On ACDC, MSD Liver, and G1020, selected supports largely preserve the
regions, shapes, and boundaries produced by Full, whereas same-width
random supports recover the main segmentation structure but exhibit
larger boundary, shape, or regional errors.
On COCO, selected supports similarly preserve object masks and category
assignments, while random supports more often miss substantial regions
or misassign categories. ADE20K exhibits the same qualitative pattern
in complex scene parsing (Supplementary Figure~\ref{fig:ade_test_examples}).
Thus, the retained performance of selected supports reflects preservation
of Full's spatial predictions rather than merely similar aggregate Dice.

\begin{table}[h]
\centering
\caption{\textbf{Test performance of sparse supports across datasets and evaluation settings.}
Every row uses frozen DINOv3 features and a freshly trained U-Net.
Retention compares the selected-support and matched Full-decoder Dice on the same test split.}
\label{tab:heldout-summary}
\label{tab:acdc-summary}
\label{tab:label128}
\label{tab:acdc-supports-main}
\setlength{\tabcolsep}{4pt}
\begin{tabular*}{\linewidth}{@{\extracolsep{\fill}}lrrrr@{}}
\toprule
Setting / support & $k/D$ & Full & Selected & \shortstack{Retention (\%)} \\
\midrule
ACDC, $32\times32$: $S^{(1)}$ & 4/384   & 0.811 & 0.772 & 95.2 \\
ACDC, $32\times32$: $S^{(2)}$ & 13/384  & 0.811 & 0.773 & 95.3 \\
ACDC, $128\times128$: $S^{(1)}$ & 4/384 & 0.842 & 0.796 & 94.5 \\
M\&Ms, native support & 4/384   & 0.822 & 0.808 & 98.3 \\
M\&Ms, transferred ACDC $S^{(1)}$ & 4/384 & 0.822 & 0.797 & 97.0 \\
MSD Liver & 11/384  & 0.764 & 0.745 & 97.5 \\
G1020 & 21/384      & 0.779 & 0.751 & 96.4 \\
COCO & 148/384      & 0.636 & 0.615 & 96.7 \\
ADE20K & 106/384    & 0.520 & 0.498 & 95.8 \\
\bottomrule
\end{tabular*}
\end{table}

\textbf{Fixed-index transfer across datasets.}
The four-channel support discovered independently on M\&Ms,
$\{26,30,78,257\}$, shares coordinates 26, 30, and 257 with
the ACDC support $S^{(1)}=\{26,30,122,257\}$.
Keeping the complete ACDC support fixed and training a fresh decoder
on M\&Ms yields 0.797 test Dice, compared with 0.822 for Full
(97.0\% retention), as shown in Table~\ref{tab:acdc-summary}.
The support discovered directly on M\&Ms reaches 0.808 test Dice
(98.3\% retention).
Thus, a substantial part of the sparse native support is shared across
the two cardiac datasets, and the complete ACDC support remains highly
predictive after fixed-index transfer, although target-specific
discovery achieves higher performance.

\begin{table}[h]
\centering
\caption{\textbf{Support width and development performance across settings.}
Random Dice is the mean over $n$ same-width supports; the last column
counts those matching or exceeding Selected.}
\label{tab:cross-setting}
\label{tab:cross-dataset}
\label{tab:cross-encoder}
\label{tab:decoder-main}
\setlength{\tabcolsep}{3.0pt}
\begin{tabular*}{\linewidth}{@{\extracolsep{\fill}}lcccccc@{}}

\toprule
Setting & \shortstack{Support\\$k/D$ (\%)} & \shortstack{Full\\ Dice} & \shortstack{Selected\\ Dice} & \shortstack{Retention \\ (\%)} & \shortstack{Random \\Dice ($n$)} & \shortstack{Random \\$\geq$ selected} \\
\midrule
\multicolumn{7}{@{}l}{\textbf{A. Dataset} (DINOv3 + U-Net)} \\
ACDC & 4/384 (1.04) & 0.807 & 0.787 & 97.5 & 0.644 (512) & 0/512 \\
M\&Ms & 4/384 (1.04) & 0.842 & 0.827 & 98.2 & 0.733 (64) & 0/64 \\
G1020 & 21/384 (5.47) & 0.794 & 0.776 & 97.7 & 0.730 (64) & 0/64 \\
MSD Liver & 11/384 (2.86) & 0.788 & 0.769 & 97.6 & 0.636 (64) & 0/64 \\
COCO & 148/384 (38.54) & 0.618 & 0.603 & 97.6 & 0.584 (64) & 0/64 \\
ADE20K & 106/384 (27.60) & 0.528 & 0.509 & 96.4 & 0.484 (64) & 0/64 \\
\addlinespace[4pt]
\multicolumn{7}{@{}l}{\textbf{B. Encoder} (ACDC + U-Net)} \\
DINOv2 & 11/384 (2.86) & 0.801 & 0.784 & 97.9 & 0.713 (64) & 0/64 \\
SAM3 & 4/256 (1.56) & 0.834 & 0.819 & 98.2 & 0.780 (64) & 0/64 \\
\addlinespace[4pt]
\multicolumn{7}{@{}l}{\textbf{C. Decoder} (ACDC + DINOv3)} \\
Transformer & 21/384 (5.47) & 0.764 & 0.745 & 97.5 & 0.558 (64) & 0/64 \\
Pointwise MLP & 67/384 (17.45) & 0.784 & 0.764 & 97.4 & 0.692 (64) & 0/64 \\
\bottomrule
\end{tabular*}
\end{table}

\textbf{Support-width dependence.}
High-retention sparse supports recur across settings, but the degree
of sparsity required to preserve performance varies substantially.
Table~\ref{tab:cross-setting} shows that selected supports remain close to their matched Full decoders even as the required support width changes by more than an order of magnitude.
Across datasets, the narrowest supports are found in the two cardiac
MRI settings, whereas broader supports are recovered for liver,
retinal, and especially natural-image segmentation.
This pattern is consistent with task-relevant information being less
concentrated in the native representation for tasks with greater visual
and semantic variation. The cardiac tasks involve a small set of recurring anatomical structures,
whereas COCO and ADE20K span 80 object and 150 semantic categories, respectively, across highly heterogeneous scenes.
On G1020, COCO, and ADE20K, Dense-STG alone retains over 95\% of
matched full-width test Dice but uses more than half of the 384 maps
in each case, substantially more than the final supports reported
in Table~\ref{tab:heldout-summary}
(Supplementary Table~\ref{tab:search-comparison}, panel~B).

The decoder comparison provides an
even more controlled contrast, with both the task and frozen DINOv3 representation held fixed. Here, the pointwise MLP yields a substantially broader support than either U-Net or the Transformer.
Unlike these decoders, it predicts independently at each spatial position and cannot aggregate information across neighboring or distant locations. Its broader support therefore indicates that decoder structure affects how efficiently information distributed across native
channels can be combined for prediction.
On the same four ACDC maps, a local convolutional decoder achieves 0.714 test Dice compared with 0.316 for the pointwise MLP despite their similar parameter counts (Supplementary Table~\ref{tab:spatial_reader}).
Support width is therefore not an intrinsic property of the frozen encoder alone: it reflects the interaction between the task, the organization of the frozen representation, and the downstream decoder. Every selected support in Table~\ref{tab:cross-setting} also outperforms the evaluated same-width random supports in its own setting, showing that coordinate choice remains important across datasets, encoders, and decoders. This advantage persists on held-out patients from M\&Ms and MSD Liver, where the selected support outperforms all 256 width-matched random supports on each dataset (Supplementary Table~\ref{tab:heldout-random}).

\section{Conclusion}

We study native supports in frozen vision representations and find
that broad redundancy can coexist with rare, extremely sparse
combinations that preserve most task-relevant predictive capability.
Their advantage over same-width random subsets shows that particular
native maps jointly carry image-dependent information that remains
accessible to freshly trained decoders without changing the native
basis. Recurring coordinates and disjoint high-performing alternatives
reveal a structured but non-unique organization, with different channel
combinations supporting comparable predictive capability.
Across medical and natural-image segmentation, high-retention support
width reflects interactions among task-specific information
requirements, the frozen representation, and the downstream decoder.
Our DINOv3 results further suggest that substantial task-relevant
information may already be accessible through sparse combinations of
unmodified native channels, motivating native-support analysis before
or alongside learned adapters, projections, or alternative feature
bases. Targeted support discovery complements random-subset analysis
by characterizing highly predictive native subsets rather than only
average robustness to channel removal. At inference, the frozen
encoder still computes all feature maps, and only the selected maps
are passed to the decoder. Understanding which supports remain
effective across tasks and decoders may inform compact feature
storage, reuse, and transfer.

\subsection*{AI use statement}
Generative AI tools were used to assist with and refine the writing. Experimental results and specific implementation details were provided by the authors. The authors are responsible for the final manuscript, references, and research conclusions.

\clearpage
\bibliography{references}
\bibliographystyle{iclr2027_conference}

\clearpage
\appendix
\section{Supplementary Information}

This supplement provides implementation details, additional ACDC analyses, uncertainty estimates, and per-run discovery results.

\setcounter{figure}{0}
\renewcommand{\thefigure}{S\arabic{figure}}
\setcounter{table}{0}
\renewcommand{\thetable}{S\arabic{table}}
\setcounter{algorithm}{0}
\renewcommand{\thealgorithm}{S\arabic{algorithm}}

\subsection{Implementation details}
\label{app:implementation}

\paragraph{Frozen encoders and feature extraction.}
For DINOv3 ViT-S/16 pretrained on LVD-1689M, we use the final-normalized patch features. Removing class and register tokens leaves 384 maps on a $32\times32$ grid. DINOv2 ViT-S/14 provides 384 final-normalized patch maps on a $37\times37$ grid after excluding the class token. For SAM3, we use the final 256-channel backbone feature-pyramid output after the visual neck. We exclude prompts and the transformer and mask decoders. All encoders remain frozen in evaluation mode. Feature maps are bilinearly resampled to $32\times32$.

\textbf{Images, maps and labels.}
Medical images are represented as two-dimensional PNG slices.
Grayscale inputs are replicated across three channels to form RGB images.
We bilinearly resize each image while preserving its aspect ratio, then
centre it on a black square canvas. The canvas side is 512, 518 or 1008
for DINOv3, DINOv2 or SAM3, respectively. Pixel intensities are divided
by 255. DINO inputs use channel means and standard deviations. SAM3 inputs use $(x-0.5)/0.5$ in each channel. Features are extracted once for each encoder and split and stored in FP32.

Except for the ACDC $128\times128$ experiment
(Supplement~\ref{app:label128}), segmentation labels are letterboxed to
$64\times64$ with nearest-neighbour interpolation and then reduced to
$32\times32$ by non-overlapping $2\times2$ mode pooling. Ties select the
smallest class ID. Decoders predict on this $32\times32$ grid.

\textbf{Data splits.}
Table~\ref{tab:dataset-splits} lists the split sizes used in this study.
The original 100 ACDC training patients are deterministically
partitioned into training and development sets, with all slices and
cardiac phases from each patient kept in the same partition.
Final evaluation uses the separate official test set.
Background-only masks are retained in all splits.

For M\&Ms~\citep{campello2021mnms}, all training patients are supervised,
including the 25 cases originally designated unlabeled whose ground truth
is now public. We retain all short-axis slices from both annotated frames,
including background-only slices.

\begin{table}[h]
\centering
\caption{\textbf{Dataset splits used in our experiments.}
Counts refer to images and subjects included in each split.
Subject counts are not applicable to COCO or ADE20K and are not reported for G1020.
NR: not reported; N/A: not applicable.}
\label{tab:dataset-splits}
\begin{tabular}{lrrrrrr}
\toprule
Dataset
& \multicolumn{2}{c}{Train}
& \multicolumn{2}{c}{Development}
& \multicolumn{2}{c}{Test} \\
\cmidrule(lr){2-3}
\cmidrule(lr){4-5}
\cmidrule(lr){6-7}
& Images & Subjects
& Images & Subjects
& Images & Subjects \\
\midrule
ACDC      & 1,091  & 80  & 366   & 20  & 996   & 50  \\
M\&Ms     & 3,860  & 175 & 806   & 34  & 3,242 & 136 \\
MSD Liver & 1,091  & 60  & 366   & 20  & 1,506 & 24  \\
G1020     & 612    & NR  & 204   & NR  & 204   & NR  \\
COCO      & 20,000 & N/A & 5,000 & N/A & 5,000 & N/A \\
ADE20K    & 16,165 & N/A & 2,000 & N/A & 4,045 & N/A \\
\bottomrule
\end{tabular}
\end{table}

For COCO, images are selected from train2017 by cycling through
foreground categories in increasing ID order. Each category has a fixed
ordering of images containing positive-area, non-crowd annotations, and
each cycle takes the next unused image for that category.
Development uses val2017. The test set is drawn from unused train2017
images using the category-round-robin procedure.
Sorted category IDs map to consecutive foreground labels, with background
0. Non-crowd masks are painted from larger to smaller area, with ties
broken by annotation ID, so smaller instances take precedence.

\textbf{Loss and optimization.}
The decoder loss is the sum of weighted pixelwise cross-entropy and one minus soft Dice. Soft-Dice intersections and denominators are pooled over valid pixels within each mini-batch, averaged over the evaluated semantic classes, and smoothed by $10^{-6}$ in both numerator and denominator.
Pixels carrying an ignore or void label are excluded from both loss terms and provide no background supervision. If $n_c$ denotes the number of valid training-grid pixels assigned to supervised class $c$, cross-entropy weights are proportional to $1/\sqrt{\max(n_c,1)}$ and normalized to have mean one over the supervised classes, including background when background
is itself a valid supervised class.

Fresh decoders are trained for 20,000 steps with AdamW using learning rate $10^{-3}$, weight decay $10^{-4}$, and
$(\beta_1,\beta_2)=(0.9,0.999)$. Training uses batch size 8, a
200-step warm-up, cosine decay to $10^{-6}$, global gradient clipping at 1.0, and FP32. Mini-batches sample training examples uniformly with replacement. Development evaluation is performed every 200 steps; we retain the best development checkpoint and choose the earlier checkpoint on ties. The primary ACDC discovery and detailed analysis use decoder seed 17. Fixed-support decoder replications additionally use seeds 23 and 41.

\textbf{Decoder architectures.}
The primary U-Net has a $1\times1$ Conv--GroupNorm--GELU stem mapping $|S|$ inputs to width 64. This is followed by two $3\times3$ blocks at width 64, stride-two stages at widths 128 and 256, and a two-block $8\times8$ bottleneck. Bilinear upsampling with skip connections restores the $32\times32$ grid. Blocks use GroupNorm and GELU without dropout, followed by a $1\times1$ classifier. Only input width varies across supports. The Transformer decoder projects memory to dimension 256. It uses 16 learned queries, six pre-normalized decoder layers, eight heads, a 2,048-dimensional feed-forward sublayer and zero dropout. Its $1\times1$ memory/mask projections produce class and mask logits. The pointwise MLP uses four width-400 Linear--LayerNorm--GELU--Dropout$(0.1)$ layers and a class projection, independently at each spatial position. 

\textbf{Exact Dice convention.}
For the medical-image settings, let $N$ be the number of evaluated
images, $C_{\rm fg}$ the number of foreground classes, and $d_{ic}$ the
hard-mask Dice for image $i$ and foreground class $c$.
Both-empty prediction/target pairs receive one, and pairs with exactly
one empty mask receive zero. We compute:
\begin{equation}
M_{\mathcal C}^{E}(S)
=
\frac{1}{N}\sum_{i=1}^{N}
\frac{1}{C_{\rm fg}}\sum_{c=1}^{C_{\rm fg}}d_{ic}.
\end{equation}
For COCO and ADE20K, intersections and predicted/target counts are pooled over the evaluation set for each evaluated semantic category before macro-averaging across categories. The two datasets differ only in the treatment of label 0: in ADE20K, label 0 denotes void pixels and is excluded entirely from metric computation; in COCO, label 0 denotes background, so foreground predictions on background pixels contribute false positives to the corresponding foreground categories.

\textbf{Dense-STG initialization.}
Gate parameters are initialized as $\alpha_j=0.5$.
At each optimization step, independent noise
$\xi_j\sim\mathcal N(0,0.5^2)$ is sampled once per channel and the
stochastic gate is
$z_j=\operatorname{clip}(\alpha_j+\xi_j,0,1)$.
The training objective adds
$\lambda\sum_j\Phi(\alpha_j/0.5)$ to the segmentation loss, where
$\Phi$ is the standard normal cumulative distribution function.
Gate and decoder parameters use the AdamW schedule specified above.
For all Dense-STG initializations, we search
$
\lambda\in
\{10^{-5},3\times10^{-5},10^{-4},3\times10^{-4},
10^{-3},3\times10^{-3},10^{-2}\}.
$

\textbf{Random-support sampling.}
At cardinality $k$, we sample supports uniformly from the native
channel set, with $k$ distinct indices per support. Duplicate supports
and the corresponding selected support are excluded.
The M\&Ms native and ACDC-transfer comparisons share the same 64
four-channel random supports, sampled with NumPy seed 20260901
and excluding both fixed supports.
For ACDC, the four-channel development comparison uses 512 random
supports. The held-out test comparison in
Table~\ref{tab:acdc-random} uses 128 prespecified random
four-channel supports.

For a fixed selected score, observing 0 successes among 512 sampled
supports gives a one-sided 95\% binomial-reference upper bound of
$1-0.05^{1/512}\approx0.583\%$.
This bounds the probability that a uniformly sampled support matches
or exceeds the selected score.
Because the number of possible supports is much larger than 512,
the binomial reference closely approximates sampling without
replacement.

\textbf{Search and evaluation cost.}
Support discovery is performed offline for each dataset-level support.
Once selected, the same channel indices are reused for all evaluation
images. Training a fresh decoder under the common budget counts as one
oracle call. A previous fresh-decoder evaluation may be reused only
when the support, feature cache, decoder seed, and complete
decoder-training configuration are identical. Knockout rankings
remain specific to the parent support and checkpoint. Reuse adds no
training call; selector training and knockout ranking are counted
separately. Supplementary Table~\ref{tab:search-comparison} reports
candidate checks and elapsed time for the ACDC deletion stage,
starting after confirmation of the 17-channel support. A check
satisfied by a cached evaluation counts toward the search budget
without incurring a new decoder fit.

\begin{figure}[!t]
\centering
\includegraphics[width=\linewidth]{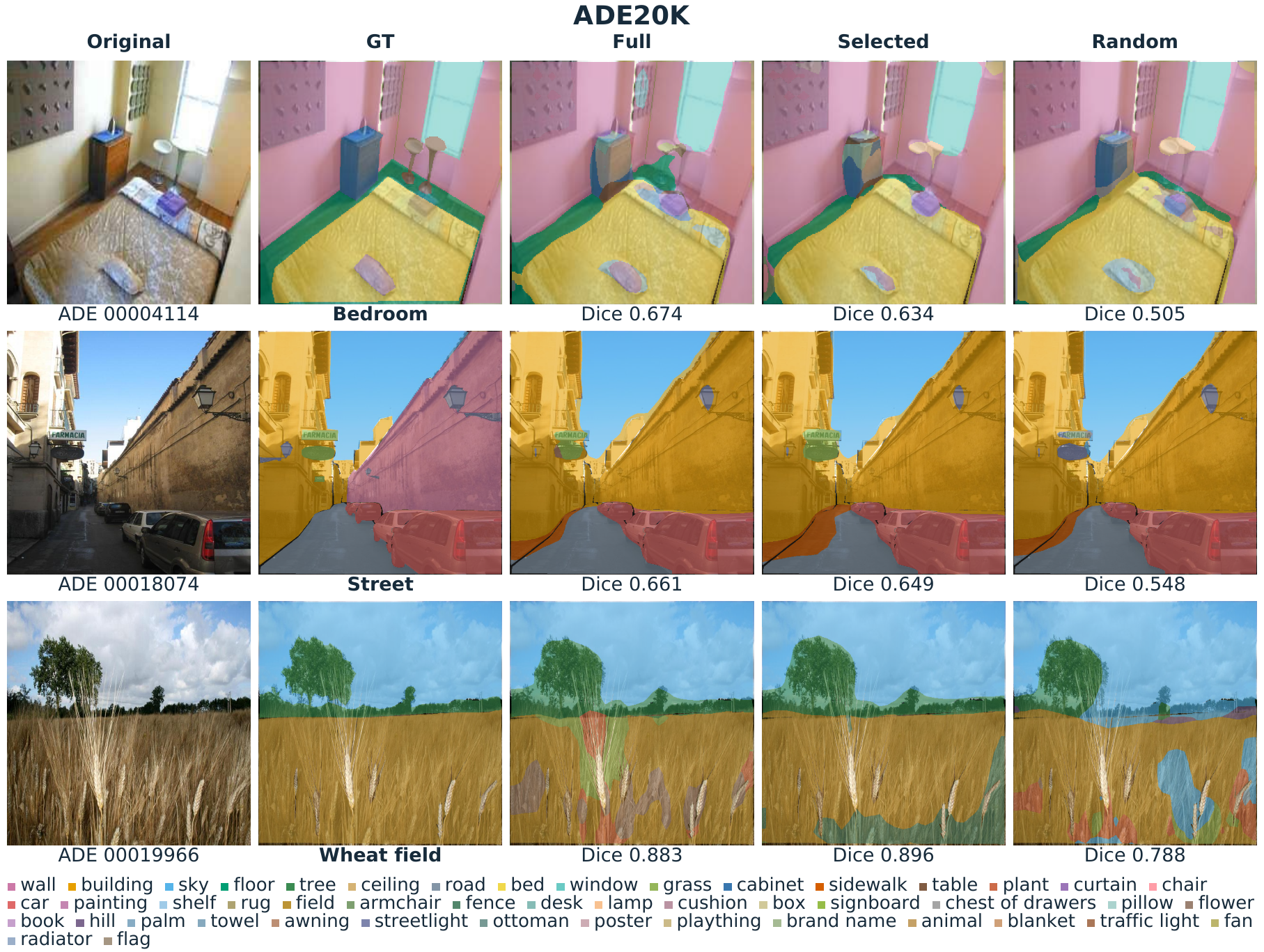}
\caption{\textbf{ADE20K test-set segmentation examples.}
Columns show the image, ground truth, Full (384 channels), Selected
(106 channels), and a fixed same-width Random support. The same Random
support is used in all rows. Numbers report per-image Dice on the
original-image masks, averaged over ground-truth semantic classes;
label 0 is void and excluded.}
\label{fig:ade_test_examples}
\end{figure}

\subsection{Exact PA-BFE controller}
\label{app:pabfe-controller}

For a current support of size $k$, the coarse-stage deletion widths are:
\begin{equation}
\mathcal B(k)=\operatorname{unique}_{\downarrow}
\left\{
\left\lfloor\frac{k}{2^j}\right\rfloor:
j\geq1,\ 
2\leq\left\lfloor\frac{k}{2^j}\right\rfloor<k
\right\},
\label{eq:coarse-schedule}
\end{equation}
where $\operatorname{unique}_{\downarrow}$ removes duplicates and orders
the remaining widths from largest to smallest.
The widths are tried in this order; after an accepted deletion,
$\mathcal B(|S|)$ is recomputed for the updated support.
If all coarse widths are rejected, control passes to the local stage.

Let $\operatorname{Rank}(S,g_S)$ denote the native-channel ordering
induced by increasing $d_i(S)$ in Eq.~\eqref{eq:knockout}, with ties
broken by native index.
Let $\operatorname{Eval}_{\mathcal C}(S')$ return the development Dice
$M_{\mathcal C}^{\mathrm{dev}}(S')$ and the corresponding decoder
$g_{S'}$ under the fresh-decoder protocol.

\begin{algorithm}[h]
\caption{Exact local-stage controller for PA-BFE}
\label{alg:local-exact}
\begin{algorithmic}[1]
\Require current passing support $S$, decoder $g_S$, fixed floor $\tau_{\mathcal C}$
\State $b\gets1$, $c\gets0$, $F\gets\varnothing$;
       $P_1\gets4$, $P_j\gets2$ for $j\geq2$
\State $r\gets\operatorname{Rank}(S,g_S)$
\While{$|S|>1$ and $F\neq S$}
  \If{$b>|S|-1$}
    \State $b\gets |S|-1$; $c\gets0$
  \EndIf
  \State $e\gets[b+1\leq |S|-1\ \text{and}\ c\geq P_b]$

  \If{$e$}
    \State $t\gets b+1$; $A\gets$ first $t$ channels of $r$
  \ElsIf{$b=1$}
    \State $t\gets1$;
           $A\gets\{$first channel of $r$ outside $F\}$
  \Else
    \State $t\gets b$; $A\gets$ first $t$ channels of $r$
  \EndIf

  \State $S'\gets S\setminus A$
  \State $(m,g_{S'})\gets\operatorname{Eval}_{\mathcal C}(S')$

  \If{$m\geq\tau_{\mathcal C}$}
    \State $(S,g_S)\gets(S',g_{S'})$
    \State $F\gets\varnothing$
    \State $r\gets\operatorname{Rank}(S,g_S)$
    \If{$e$}
      \State $b\gets t$; $c\gets1$
    \Else
      \State $b\gets t$; $c\gets c+1$
    \EndIf
  \Else
    \State $c\gets0$
    \If{$t=1$}
      \State $F\gets F\cup A$; $b\gets1$
    \ElsIf{$e$}
      \State $P_b\gets2P_b$
    \Else
      \State $P_{t-1}\gets2P_{t-1}$;
             $b\gets\max(1,\lfloor t/2\rfloor)$
    \EndIf
  \EndIf
\EndWhile
\State \Return $S,F$
\end{algorithmic}
\end{algorithm}

\subsection{Random-support frontier and test uncertainty}
\label{app:acdc}

\subsubsection{Test random-support frontier}
Table~\ref{tab:acdc-random} reports test scores and support counts across ACDC widths; Figure~\ref{fig:acdc-landscape} shows the development distributions. Sampling is specified in Supplement~\ref{app:implementation}.

\begin{table}[!htbp]
\centering
\caption{\textbf{ACDC random-support frontier on test data.} Random Dice entries are means across $n$ evaluated supports. Full and $S^{(1)}$ are included as references.}
\label{tab:acdc-random}
\setlength{\tabcolsep}{6pt}
\begin{tabular}{lrrr}
\toprule
Support & $k$ & Test $n$ & Test Dice \\
\midrule
Full & 384 & 1 & 0.811 \\
Selected $S^{(1)}$ & 4 & 1 & 0.772 \\
Uniform random &   4 & 128 & 0.628 \\
Uniform random &   8 & 128 & 0.682 \\
Uniform random &  16 & 128 & 0.724 \\
Uniform random &  32 & 128 & 0.753 \\
Uniform random &  48 &   8 & 0.770 \\
Uniform random &  64 &   8 & 0.775 \\
Uniform random & 128 &   8 & 0.789 \\
\bottomrule
\end{tabular}
\end{table}

\subsubsection{Test uncertainty}
\label{app:uncertainty}

For every ACDC interval, each paired bootstrap replicate samples 50 patients with replacement, retains all slices of each sampled patient and recomputes image-mean foreground Dice. We use 10,000 replicates and the 2.5th/97.5th percentiles, recomputing retention as a ratio within each replicate. This respects patient clustering while preserving the image-weighted estimand. The intervals quantify patient-sampling uncertainty for each fixed trained decoder. Table~\ref{tab:fixed-support-test}(b) reports the fixed-support results and paired intervals.

\subsection{Fixed-support ACDC follow-ups}
\label{app:acdc-followups}

These experiments keep the discovered supports and decoder family fixed, using the ACDC splits, features and training protocol in Supplement~\ref{app:implementation}. All selected and same-width random supports are fixed before these additional decoders are trained and tested.

\subsubsection{Finer label supervision and evaluation}
\label{app:label128}

Original masks are resized directly using nearest-neighbour interpolation while preserving the aspect ratio, and are then centred on a $128\times128$ canvas. Feature maps, training-only feature means and support indices remain fixed. Bilinear interpolation maps $32\times32$ U-Net logits to $128\times128$ before loss and hard-mask scoring. We train ten fresh seed-17 decoders for 20,000 steps: Full, $S^{(1)}$ and eight prespecified random four-channel supports, using the training-only class weights and checkpoint-selection rule.

Full and $S^{(1)}$ achieve 0.836 and 0.794 development Dice (95.0\% retention). 
Same-width random supports achieve $0.672\pm0.031$ development Dice and $0.665\pm0.025$ test Dice (mean $\pm$ population SD). Table~\ref{tab:heldout-summary} reports the Full and selected test scores. Under the bootstrap in Supplement~\ref{app:uncertainty}, test support-minus-Full Dice is $-0.046$ (95\% interval $[-0.059,-0.033]$), and retention is 94.5\% (92.9--96.1\%). The selected support remains above the random mean. Each support is compared with Full on the same label grid.

\subsubsection{Decoder initialization and fixed-support test uncertainty}
\label{app:second-followup}

With $S^{(1)}$ and $S^{(2)}$ fixed, decoders use seeds 17, 23 and 41 under the original $32\times32$ protocol, each paired with the same-seed Full decoder. Table~\ref{tab:fixed-support-seeds}(a,b) preserves their development and test results. Eight fixed random 13-channel decoders average $0.703\pm0.015$ test Dice (population SD). These experiments vary decoder initialization. Across the six fixed-support test comparisons, retention ranges from 93.7\% to 96.5\% (Table~\ref{tab:fixed-support-seeds}).
For seed 17, the displayed test Dice of $S^{(1)}$ is 0.039 lower than that of Full. Absolute-Dice 95\% intervals are $[0.802,0.819]$ for Full and $[0.756,0.787]$ for $S^{(1)}$. Bootstrap intervals use the underlying predictions.

\begin{table}[!htbp]
\centering
\caption{\textbf{Decoder-seed variation for the fixed ACDC supports.} All comparisons use same-seed Full decoders and $32\times32$ labels.}
\label{tab:fixed-support-seeds}
\label{tab:fixed-support-development}
\label{tab:fixed-support-test}
\setlength{\tabcolsep}{3pt}
\noindent\textbf{(a) Development performance}\par\smallskip
\begin{tabular*}{\linewidth}{@{\extracolsep{\fill}}rrrrrrr@{}}
\toprule
& & \multicolumn{3}{c}{$S^{(1)}$: 4 channels} & \multicolumn{2}{c}{$S^{(2)}$: 13 channels} \\
\cmidrule(lr){3-5}\cmidrule(lr){6-7}
Seed & \shortstack{Full\\Dev. Dice} & \shortstack{Selected\\Dev. Dice} & $\Delta_{\mathrm{dev}}$ & \shortstack{Dev.\\retention (\%)} & \shortstack{Selected\\Dev. Dice} & \shortstack{Dev.\\retention (\%)} \\
\midrule
17 & 0.807 & 0.787 & $-0.020$ & 97.5 & 0.787 & 97.5 \\
23 & 0.808 & 0.776 & $-0.032$ & 96.0 & 0.782 & 96.8 \\
41 & 0.815 & 0.774 & $-0.041$ & 95.0 & 0.783 & 96.1 \\
\bottomrule
\end{tabular*}
\par\medskip
\noindent\textbf{(b) Test performance and paired patient-bootstrap intervals}\par\smallskip
\begin{tabular*}{\linewidth}{@{\extracolsep{\fill}}lrrrrrl@{}}
\toprule
Support & Seed & \shortstack{Full\\test Dice} & \shortstack{Selected\\test Dice} & \shortstack{Test\\retention (\%)} & \shortstack{Test retention\\95\% CI (\%)} & \shortstack{Test Dice gap\\95\% CI} \\
\midrule
$S^{(1)}$ & 17 & 0.811 & 0.772 & 95.2 & [93.5, 96.9] & $[-0.053,-0.025]$ \\
$S^{(2)}$ & 17 & 0.811 & 0.773 & 95.3 & [93.9, 96.8] & $[-0.050,-0.026]$ \\
\addlinespace[2pt]
$S^{(1)}$ & 23 & 0.811 & 0.765 & 94.3 & [91.8, 96.5] & $[-0.067,-0.028]$ \\
$S^{(2)}$ & 23 & 0.811 & 0.760 & 93.7 & [91.9, 95.3] & $[-0.066,-0.038]$ \\
\addlinespace[2pt]
$S^{(1)}$ & 41 & 0.793 & 0.765 & 96.5 & [94.9, 98.0] & $[-0.040,-0.015]$ \\
$S^{(2)}$ & 41 & 0.793 & 0.765 & 96.5 & [94.9, 97.9] & $[-0.041,-0.016]$ \\
\bottomrule
\end{tabular*}
\par\smallskip
\parbox{\linewidth}{Dev. denotes development; $\Delta_{\mathrm{dev}}$ is $S^{(1)}-$Full development Dice. Test uses 996 slices from 50 official ACDC test patients; Dice gaps are support minus Full. CIs use 10,000 paired patient-bootstrap replicates to quantify patient-sampling uncertainty for each trained decoder. Displayed retention and point differences use the reported three-decimal Dice; bootstrap intervals use the underlying predictions.}
\end{table}

\subsection{ACDC support controls}
\label{app:selected-controls}

\subsubsection{Training-statistic controls}
\label{app:mechanism}

We rank native channels by RMS activation or variance over uncentered training features, before the channelwise centering used for decoder training. The Top-4 supports are $\{112,116,341,350\}$ for RMS and $\{21,26,112,341\}$ for variance; each uses the seed-17 U-Net protocol. The selected support differs from both: channel 30 ranks 350th by RMS and 321st by variance.

On the test set, Full, $S^{(1)}$, RMS Top-4 and variance Top-4 score 0.811, 0.772, 0.655 and 0.707 Dice. The selected support exceeds RMS Top-4 by 0.117 (95\% interval $[0.101,0.131]$) and variance Top-4 by 0.065 ($[0.047,0.083]$), using the paired patient bootstrap in Supplement~\ref{app:uncertainty}.

\subsubsection{Image-dependent variation beyond a fixed spatial field}
\label{app:mean-field}

Replacing each selected field with its pixelwise average over the 1,091 centered training examples preserves four $32\times32$ maps while removing image-specific variation. Fresh U-Nets at seeds 17, 23 and 41 use the original 20,000-step protocol and development-selected checkpoints. For seed 17, real features exceed the fixed mean field by 0.508 test Dice (paired patient-bootstrap 95\% interval $[0.466,0.549]$). Thus, image-dependent variation contributes beyond the retained spatial template.

\Needspace{10\baselineskip}
\subsection{Sensitivity to the acceptance tolerance}
\label{app:tolerance}

We repeat discovery with ten additional random seeds using the same
ACDC split, frozen DINOv3 features, and U-Net evaluation protocol,
with 20,000 steps per model. Each run uses one seed for Full,
Dense-STG, physical confirmation, and PA-BFE. For each seed, we use
the Dense-STG grid specified in Supplement~\ref{app:implementation}
and physically confirm every distinct nonempty final-gate support with
a fresh decoder. A candidate passes if its development Dice is at
least the same-seed, unrounded Full Dice minus 0.02. After all
confirmations, we select the smallest passing support.

The detailed $S^{(1)}$ case uses gate seed 1701 and decoder seed 17.
Its 17-channel candidate is the smallest passing support in the
seven-point grid, and PA-BFE reduces it through
$17\to9\to5\to4$. The ten additional runs use the same controller and
seed assignment.

Follow-up PA-BFE searches relax
$\epsilon_{\mathrm{search}}$ from 0.02 to 0.04 in
Eq.~\eqref{eq:acceptance}. Each follow-up shares the same Full
reference as its paired 0.02 run and either restarts from the confirmed
pre-search support or continues from the 0.02 endpoint. Completed
fresh-decoder evaluations are reused under the matching conditions
specified in Supplement~\ref{app:implementation}; unevaluated supports
receive fresh decoders. Search stops when a complete singleton scan
rejects every candidate.

Table~\ref{tab:tolerance-paired} reports all ten paired endpoints in
the original run order. All endpoints are evaluated on the same 996
test slices from 50 ACDC patients. These ten pairs exclude the original
$S^{(1)}$ discovery.

\begin{table}[!htbp]
\centering
\caption{\textbf{Paired ACDC discovery at two acceptance tolerances.}
Acceptance uses development Dice; endpoint scores are reported on the
test set. Retention is computed from unrounded scores.}
\label{tab:tolerance-paired}
\label{tab:tolerance-002}
\label{tab:tolerance-004}
\setlength{\tabcolsep}{2.8pt}
\begin{tabular*}{\linewidth}{@{\extracolsep{\fill}}cccclcc@{}}
\toprule
Seed & \shortstack{Confirmed\\start $k$} & $\epsilon_{\mathrm{search}}$ & \shortstack{Final\\$k$} & Final support & \shortstack{Test\\Dice} & \shortstack{Test\\retention (\%)} \\
\midrule
\multirow{2}{*}{0} & \multirow{2}{*}{19} & 0.02 & 5 & $\{26,\allowbreak30,\allowbreak122,\allowbreak247,\allowbreak257\}$ & 0.784 & 98.49 \\
 &  & 0.04 & 4 & $\{26,\allowbreak30,\allowbreak122,\allowbreak257\}$ & 0.778 & 97.75 \\
\addlinespace[2pt]
\multirow{2}{*}{7} & \multirow{2}{*}{20} & 0.02 & 6 & $\{26,\allowbreak30,\allowbreak122,\allowbreak213,\allowbreak247,\allowbreak257\}$ & 0.781 & 97.49 \\
 &  & 0.04 & 4 & $\{26,\allowbreak122,\allowbreak247,\allowbreak257\}$ & 0.762 & 95.05 \\
\addlinespace[2pt]
\multirow{2}{*}{8194} & \multirow{2}{*}{19} & 0.02 & 6 & $\{26,\allowbreak30,\allowbreak122,\allowbreak213,\allowbreak247,\allowbreak257\}$ & 0.785 & 97.28 \\
 &  & 0.04 & 4 & $\{26,\allowbreak30,\allowbreak122,\allowbreak257\}$ & 0.772 & 95.76 \\
\addlinespace[2pt]
\multirow{2}{*}{42} & \multirow{2}{*}{21} & 0.02 & 8 & $\{13,\allowbreak26,\allowbreak78,\allowbreak122,\allowbreak213,\allowbreak247,\allowbreak257,\allowbreak323\}$ & 0.784 & 97.59 \\
 &  & 0.04 & 5 & $\{13,\allowbreak26,\allowbreak122,\allowbreak257,\allowbreak323\}$ & 0.777 & 96.76 \\
\addlinespace[2pt]
\multirow{2}{*}{9128} & \multirow{2}{*}{24} & 0.02 & 6 & $\{13,\allowbreak30,\allowbreak78,\allowbreak122,\allowbreak257,\allowbreak309\}$ & 0.778 & 96.39 \\
 &  & 0.04 & 4 & $\{13,\allowbreak30,\allowbreak122,\allowbreak257\}$ & 0.773 & 95.77 \\
\addlinespace[2pt]
\multirow{2}{*}{884284} & \multirow{2}{*}{18} & 0.02 & 5 & $\{4,\allowbreak26,\allowbreak30,\allowbreak122,\allowbreak257\}$ & 0.770 & 95.51 \\
 &  & 0.04 & 4 & $\{26,\allowbreak30,\allowbreak122,\allowbreak257\}$ & 0.764 & 94.68 \\
\addlinespace[2pt]
\multirow{2}{*}{3} & \multirow{2}{*}{23} & 0.02 & 7 & $\{21,\allowbreak26,\allowbreak122,\allowbreak213,\allowbreak247,\allowbreak257,\allowbreak323\}$ & 0.783 & 96.94 \\
 &  & 0.04 & 4 & $\{21,\allowbreak26,\allowbreak122,\allowbreak257\}$ & 0.784 & 96.98 \\
\addlinespace[2pt]
\multirow{2}{*}{69} & \multirow{2}{*}{6} & 0.02 & 5 & $\{26,\allowbreak30,\allowbreak78,\allowbreak122,\allowbreak257\}$ & 0.782 & 96.72 \\
 &  & 0.04 & 3 & $\{26,\allowbreak122,\allowbreak257\}$ & 0.758 & 93.78 \\
\addlinespace[2pt]
\multirow{2}{*}{1395} & \multirow{2}{*}{6} & 0.02 & 6 & $\{26,\allowbreak30,\allowbreak99,\allowbreak122,\allowbreak213,\allowbreak257\}$ & 0.773 & 96.80 \\
 &  & 0.04 & 3 & $\{30,\allowbreak122,\allowbreak257\}$ & 0.764 & 95.64 \\
\addlinespace[2pt]
\multirow{2}{*}{353604} & \multirow{2}{*}{6} & 0.02 & 6 & $\{26,\allowbreak30,\allowbreak122,\allowbreak213,\allowbreak257,\allowbreak304\}$ & 0.782 & 96.66 \\
 &  & 0.04 & 4 & $\{26,\allowbreak30,\allowbreak122,\allowbreak257\}$ & 0.763 & 94.30 \\
\bottomrule
\end{tabular*}
\end{table}

\newpage
\subsection{Anatomical information and spatial aggregation}
\label{app:anatomy-spatial}

\subsubsection{Anatomical alignment of selected native channels}
\label{app:anatomical-alignment}

To characterize the anatomical information carried by the selected
maps, we compared their responses with cardiac structure labels on
the ACDC development set. Within the primary four-channel support,
channel 257 showed the strongest full-image discrimination for both
the left and right ventricular cavities (AUROC 0.949 and 0.907,
respectively). At the support level, both the primary set and its
disjoint 13-channel alternative exceeded their width-matched random
controls in mean anatomical AUROC within the cardiac foreground
(Table~\ref{tab:acdc_anatomy_alignment}).

\begin{table}[htbp]
\centering
\caption{Anatomical alignment of selected native channels on the ACDC
development set (20 patients, 366 slices). Channel response directions
were fixed on training data. Full-image AUROC is reported one structure
versus the rest. Within-heart AUROC is averaged across channels and
structures. Each random mean uses 512 width-matched supports.
Confidence intervals for the selected-minus-random difference use
2,000 patient-bootstrap resamples.}
\label{tab:acdc_anatomy_alignment}
\begin{tabular*}{\linewidth}{@{\extracolsep{\fill}}lccc@{}}
\toprule
\multicolumn{4}{@{}l}{\textbf{Full-image AUROC by channel and structure}} \\
Channel & LV & MYO & RV \\
\midrule
26  & 0.518          & 0.590 & 0.613          \\
30  & 0.750          & 0.733 & 0.750          \\
122 & 0.814          & 0.701 & 0.780          \\
257 & \textbf{0.949} & 0.782 & \textbf{0.907} \\
\midrule
\multicolumn{4}{@{}l}{\textbf{Mean within-heart AUROC by support}} \\
Support & Selected & Random mean & Difference [95\% CI] \\
\midrule
$S^{(1)}$ (4 channels)  & 0.610 & 0.584 & +0.026 [0.007, 0.045] \\
$S^{(2)}$ (13 channels) & 0.620 & 0.585 & +0.035 [0.028, 0.043] \\
\bottomrule
\end{tabular*}
\end{table}

\subsubsection{Spatial aggregation and support width}
\label{app:spatial-reader}

Table~\ref{tab:spatial_reader} compares a pointwise MLP and a local
convolutional decoder of similar parameter count on the same frozen
ACDC features. With all 384 maps, the two decoders differ by only
0.021 in test Dice. Restricting both to the four maps in $S^{(1)}$
widens the gap to 0.398 in favor of the convolutional decoder.
The independent searches show a corresponding difference in support
width: the convolutional decoder retains over 95\% of its full-width
Dice with 29 maps, whereas the pointwise MLP uses 67 maps for
comparable retention. This pattern suggests that access to neighboring
locations helps the decoder use a narrower set of native maps.

\begin{table}[htbp]
\centering
\caption{Spatial aggregation and support width on ACDC. Both decoders
use seed 17 and are evaluated on the same 996 test slices from
50 patients using the original $32\times32$ Dice protocol.
Fixed $S^{(1)}$ uses channels $\{26,30,122,257\}$ for both decoders.
The final three columns report each decoder's independently selected
support and its test performance relative to its own full-width score.}
\label{tab:spatial_reader}
\begin{tabular*}{\linewidth}{@{\extracolsep{\fill}}lrrrrr@{}}
\toprule
Decoder
  & \shortstack{Full\\Dice}
  & \shortstack{Fixed $S^{(1)}$\\Dice}
  & \shortstack{Selected\\channels}
  & \shortstack{Selected\\Dice}
  & Retention \\
\midrule
Pointwise MLP       & 0.776 & 0.316 & 67 & 0.738 & 95.09\% \\
Local convolutional & 0.797 & 0.714 & 29 & 0.766 & 96.14\% \\
\bottomrule
\end{tabular*}
\end{table}

\subsection{Comparison of search algorithms}
\label{app:search-comparison}

Table~\ref{tab:search-comparison} compares PA-BFE with exhaustive
greedy, first-improvement greedy, and random-order deletion on ACDC.
All searches start from the same 17-channel Dense-STG support and
use the same acceptance threshold, set 0.02 Dice below the matched
full decoder on the development set. PA-BFE can propose blocks of
channels for removal. Exhaustive greedy evaluates all single-channel
deletions before choosing the best admissible one, first-improvement
greedy accepts the first admissible deletion in its ranking, and
random-order deletion tests channels in a randomized order.
As a baseline, the Dense-STG support alone achieves 0.780 test
Dice with a fresh decoder, retaining 96.18\% of its matched
full-width score.

\begin{table}[htbp]
\centering
\caption{Search strategies on ACDC and Dense-STG performance across
datasets. Panel A reports the last accepted support within 17 candidate
checks and the result at completion. Times cover the deletion stage
on one GH200 GPU. The PA-BFE row uses the original search reported in
Supplement~\ref{app:tolerance}. Random-order entries are means over
five runs. Panel B reports fresh-decoder test Dice for Dense-STG
supports and retention relative to their matched full-width decoders.
The final support widths from Table~\ref{tab:heldout-summary} are
included for comparison.}
\label{tab:search-comparison}

\begin{tabular*}{\linewidth}{@{\extracolsep{\fill}}lcccccc@{}}
\toprule
\multicolumn{7}{@{}l}{\textbf{A. Deletion strategies on ACDC}} \\
\multirow[c]{2}{*}{Method}
& \multicolumn{2}{c}{Within 17 checks}
& \multicolumn{4}{c}{At completion} \\
\cmidrule(lr){2-3}\cmidrule(l){4-7}
  & Width & Test Dice & Width & Test Dice & Checks & Min. \\
\midrule
Dense-STG alone          & --- & ---   & 17  & 0.780 & 0    & ---    \\
PA-BFE                   & 4   & 0.772 & 4   & 0.772 & 9    & 23.1   \\
Exhaustive greedy        & 16  & 0.781 & 6   & 0.775 & 138  & 368.8  \\
First-improvement greedy & 5   & 0.768 & 5   & 0.768 & 19   & 48.65  \\
Random-order deletion    & 8.2 & 0.776 & 7.4 & 0.774 & 22.6 & 56.36  \\
\bottomrule
\end{tabular*}
\par
\begin{tabular*}{\linewidth}{@{\extracolsep{\fill}}lcccccc@{}}
\multicolumn{7}{@{}l}{\textbf{B. Dense-STG alone across datasets}} \\
& ACDC & M\&Ms & MSD Liver & G1020 & COCO & ADE20K \\
\midrule
Dense-STG width
  & 17 & 7 & 23 & 211 & 350 & 195 \\
Final support width
  & 4 & 4 & 11 & 21 & 148 & 106 \\
Dense-STG test Dice
  & 0.780 & 0.803 & 0.735 & 0.784 & 0.635 & 0.502 \\
Dense-STG retention
  & 96.18\% & 97.60\% & 96.19\% & 100.66\% & 99.92\% & 96.58\% \\
\bottomrule
\end{tabular*}
\end{table}

Greedy and random-order deletion also recover compact, predictive
supports on ACDC (Table~\ref{tab:search-comparison}, panel~A).
Across all six datasets, Dense-STG alone retains over 95\% of
its matched full-width test Dice. On G1020, COCO, and ADE20K,
however, it retains more than half of the 384 channels, while
the final supports reported in Table~\ref{tab:heldout-summary}
are substantially narrower
(Table~\ref{tab:search-comparison}, panel~B).

\subsection{Support selection beyond ACDC}
\label{app:non-acdc-supports}

\subsubsection{Held-out comparison with width-matched random supports}
\label{app:heldout-random}

Table~\ref{tab:heldout-random} extends the development-set comparison
in Table~\ref{tab:cross-setting} to held-out patients on M\&Ms and
MSD Liver. On each dataset, we compared the selected support with
256 random supports of the same width. None reached the selected
support's test Dice on either dataset. 

\begin{table}[h]
\centering
\caption{Selected and width-matched random supports on held-out
patients. Random mean and SD summarize test Dice across 256 supports
per dataset. The 95\% patient-bootstrap interval is for the difference
between the selected score and the random mean. The last column counts
random supports that matched or exceeded the selected score.}
\label{tab:heldout-random}
\begin{tabular*}{\linewidth}{@{\extracolsep{\fill}}lcccr@{}}
\toprule
\multirow[c]{2}{*}{Dataset}
  & \multirow[c]{2}{*}{Width}
  & Random Dice      & Selected $-$ random & Random \\
  &                  & (mean $\pm$ SD)     & (95\% CI) & $\geq$ selected \\
\midrule
M\&Ms     & 4  & $0.707 \pm 0.020$ & $0.100\;[0.092,\,0.107]$ & 0/256 \\
MSD Liver & 11 & $0.634 \pm 0.026$ & $0.111\;[0.078,\,0.122]$ & 0/256 \\
\bottomrule
\end{tabular*}
\end{table}

\subsubsection{Disjoint supports and repeated discovery}
\label{app:disjoint-repeated-discovery}

Excluding all channels of the original support still yielded
high-performing alternatives on both M\&Ms and MSD Liver
(Table~\ref{tab:disjoint-repeated}, panel~A). On M\&Ms, six other
maps sufficed to retain more than 95\% of full-width test Dice.
On MSD Liver, the disjoint search reached comparable retention
with a substantially wider set of 65 maps. With all channels
available, two additional searches per dataset also recovered
high-retention supports, although their widths varied across
seeds (Table~\ref{tab:disjoint-repeated}, panel~B).

\begin{table}[htbp]
\centering
\caption{Disjoint supports and independent searches on M\&Ms and
MSD Liver. Panel A excludes all coordinates of the original
support (4 on M\&Ms and 11 on MSD Liver). Panel B uses the full
channel set for the original search (seed 17) and two additional
searches (seeds 23 and 41). Retention is computed from unrounded
test Dice relative to the matched full-width decoder for each run.}
\label{tab:disjoint-repeated}
\begin{tabular*}{\linewidth}{@{\extracolsep{\fill}}lccccr@{}}
\toprule
\multicolumn{6}{@{}l}{\textbf{A. Search excluding the original support}} \\
Dataset & Overlap & Width & Selected Dice & Full Dice & Retention \\
\midrule
M\&Ms     & 0 &  6 & 0.791 & 0.823 & 96.04\% \\
MSD Liver & 0 & 65 & 0.727 & 0.764 & 95.20\% \\
\midrule
\multicolumn{6}{@{}l}{\textbf{B. Independent searches over all channels}} \\
Dataset & Seed & Width & Selected Dice & Full Dice & Retention \\
\midrule
\multirow[c]{3}{*}{M\&Ms}
  & 17 &  4 & 0.808 & 0.822 & 98.29\% \\
  & 23 &  3 & 0.798 & 0.823 & 96.98\% \\
  & 41 &  2 & 0.796 & 0.820 & 97.11\% \\
\midrule
\multirow[c]{3}{*}{MSD Liver}
  & 17 & 11 & 0.745 & 0.764 & 97.48\% \\
  & 23 & 26 & 0.724 & 0.760 & 95.24\% \\
  & 41 & 10 & 0.732 & 0.762 & 96.08\% \\
\bottomrule
\end{tabular*}
\end{table}

\subsection{Volumetric evaluation and support stability}
\label{app:volume-stability}

\subsubsection{Class-wise volumetric Dice}
\label{app:volumetric-dice}

To test whether the high retention observed with slice-averaged Dice
persists at the volume level, we compare the four-channel and
full-width decoders on ACDC and M\&Ms using the original-resolution masks. Dice is computed separately for each foreground structure present in the reference volume, so a slice on which both masks are empty contributes no separate score. The four-channel supports retain high mean volumetric Dice relative to their matched full-width decoders (Table~\ref{tab:volumetric-dice}).

\begin{table}[h]
\centering
\caption{Class-wise volumetric Dice on ACDC and M\&Ms. Scores are
averaged over cardiac phases within each patient, then across patients.
Retention is relative to the full-width decoder, with 95\% CIs from
10,000 paired patient-bootstrap resamples.}
\label{tab:volumetric-dice}
\begin{tabular*}{\linewidth}{@{\extracolsep{\fill}}ccccc@{}}
\toprule
Dataset & Structure & Full Dice & Selected Dice & Retention [95\% CI] \\
\midrule
\multirow[c]{4}{*}{ACDC}
  & LV   & 0.798 & 0.785 & 98.40\% [97.51, 99.25]  \\
  & MYO  & 0.590 & 0.588 & 99.65\% [98.67, 100.61] \\
  & RV   & 0.754 & 0.732 & 97.02\% [94.90, 99.05]  \\
  & Mean & 0.714 & 0.702 & 98.26\% [97.18, 99.26]  \\
\midrule
\multirow[c]{4}{*}{M\&Ms}
  & LV   & 0.759 & 0.765 & 100.75\% [99.61, 101.84] \\
  & MYO  & 0.589 & 0.577 &  97.96\% [97.01, 98.98]  \\
  & RV   & 0.741 & 0.728 &  98.34\% [96.86, 99.71]  \\
  & Mean & 0.696 & 0.690 &  99.11\% [98.20, 99.97]  \\
\bottomrule
\end{tabular*}
\end{table}

\subsubsection{Support stability across decoder seeds and patient splits}
\label{app:support-stability}

Using the mean development Dice across three decoder seeds to
determine deletion acceptance, the search recovered a four-channel
support that shared three coordinates with the original $S^{(1)}$.
All four three-channel subsets of $S^{(1)}$ fell below the
corresponding Dice threshold at every seed. On two alternative
patient splits, discovery again yielded compact supports with high
held-out test retention (Table~\ref{tab:support-stability}).

\begin{table}[htbp]
\centering
\caption{Support stability on ACDC.
Panel A reports development Dice. A support passes if its mean
across seeds is within 0.020 of the full decoder's mean or higher.
Panel B reports test Dice on the same held-out patients after
discovery on two alternative training and development splits.
Jaccard overlap is measured against the original
$S^{(1)}=\{26,30,122,257\}$.}
\label{tab:support-stability}
\begin{tabular*}{\linewidth}{@{\extracolsep{\fill}}lccccc@{}}
\toprule
\multicolumn{6}{@{}l}{\textbf{A. Development Dice across decoder seeds}} \\
Retained channels & Width & Seed 17 & Seed 23 & Seed 41 & Mean \\
\midrule
Full decoder            & 384 & 0.807 & 0.808 & 0.815 & 0.810 \\
Acceptance threshold     & & 0.787 & 0.788 & 0.795 & \textbf{0.790} \\
\midrule
$\{30,78,122,257\}$ (joint search)
                          & 4 & 0.795 & 0.791 & 0.791 & \textbf{0.792} \\
$\{26,30,122,257\}$ (original)
                          & 4 & 0.787 & 0.776 & 0.774 & 0.779 \\
\midrule
\multicolumn{6}{@{}l}{Remaining subsets of the joint-search support} \\
$\{78,122,257\}$ & 3 & 0.768 & 0.774 & 0.778 & 0.773 \\
$\{30,78,257\}$  & 3 & 0.772 & 0.773 & 0.781 & 0.775 \\
$\{30,78,122\}$  & 3 & 0.718 & 0.722 & 0.727 & 0.722 \\
\midrule
\multicolumn{6}{@{}l}{Remaining subsets of the original support} \\
$\{30,122,257\}$          & 3 & 0.772 & 0.764 & 0.777 & 0.771 \\
$\{26,122,257\}$          & 3 & 0.767 & 0.758 & 0.760 & 0.762 \\
$\{26,30,257\}$           & 3 & 0.779 & 0.772 & 0.765 & 0.772 \\
$\{26,30,122\}$           & 3 & 0.746 & 0.739 & 0.739 & 0.741 \\
\midrule
\multicolumn{6}{@{}l}{\textbf{B. Test performance across patient splits}} \\
Split & Width & Full Dice & Selected Dice & Retention & Jaccard \\
\midrule
A & 4 & 0.801 & 0.778 & 97.20\% & 0.600 \\
B & 8 & 0.795 & 0.792 & 99.63\% & 0.500 \\
\bottomrule
\end{tabular*}
\end{table}

\end{document}